\documentclass[10pt,twocolumn,letterpaper]{article}

\usepackage[pagenumbers]{cvpr} 

\usepackage{amsmath,amsfonts}
\usepackage{algorithmicx,algpseudocode}
\usepackage{algorithm}
\usepackage{array}
\usepackage{subcaption}
\usepackage{textcomp}
\usepackage{url}
\usepackage{verbatim}
\usepackage{graphicx}

\usepackage{float}
\usepackage{booktabs}
\usepackage{tabularx}
\usepackage{multirow}
\usepackage{makecell}
\usepackage{pifont}
\usepackage{stfloats}
\usepackage[table]{xcolor}
\usepackage{natbib}
\usepackage{needspace}
\usepackage[most]{tcolorbox}

\newtcblisting{PromptBox}{
  enhanced,
  breakable,
  listing only,
  colback=black!3,
  colframe=black!65,
  boxrule=0.6pt,
  arc=2pt,
  left=2mm,
  right=2mm,
  top=1.5mm,
  bottom=1.5mm,
  listing options={
    basicstyle=\ttfamily\scriptsize,
    breaklines=true,
    columns=fullflexible,
    keepspaces=true,
    showstringspaces=false
  }
}

\definecolor{cvprblue}{rgb}{0.21,0.49,0.74}
\usepackage[pagebackref,breaklinks,colorlinks,allcolors=cvprblue]{hyperref}

\def\confName{CVPR}
\def\confYear{2027}

\title{R$^2$EC: A Reasoning-centric Referring Expression Comprehension Benchmark with Progressive Reasoning Agent}

\author{
Zongjian Wu$^{1}$,
Tong Zhang$^{1}$,
Shijie Zhang$^{1}$,
Lei Zhang$^{1,\dagger}$\\
$^{1}$School of Microelectronics and Communication Engineering, Chongqing University\\
Chongqing 400044, China\\
{\tt\small \{zongjianwu, 20254654, 202512131128\}@stu.cqu.edu.cn}\\
{\tt\small leizhang@cqu.edu.cn}
}

\begin{document}
\maketitle

\begingroup
\renewcommand{\thefootnote}{}
\footnotetext{$^{\dagger}$Corresponding author.}
\endgroup

\begin{abstract}
Referring Expression Comprehension (REC) aims to detect visual targets by the given images and corresponding natural language expressions. Despite recent advances in vision-language models, existing REC benchmarks cover limited reasoning scenarios and impose restrictive task settings, typically assuming that each expression maps to a unique object. To address these limitations, we introduce R$^2$EC, a reasoning-centric benchmark for open-world REC. R$^2$EC features three key advancements: (1) diverse reasoning scenarios including forged sample reasoning, artistic and sports understanding, visually intensive settings, and more; (2) variable target counts covering none-target, single-target, and multi-target scenarios; (3) flexible image inputs supporting single-image and multi-image inputs. Furthermore, as conventional metrics are insufficient for this generalized task setting, we propose Generalized Grounding Accuracy Metric (GGA), a unified metric for evaluating REC performance across diverse scenarios. Finally, we develop a progressive reasoning agent (ProRA), which decouples complex expressions into core semantics and sub-evidences via a three-stage Observation–Candidate Generation–Verification cascade, alleviating target omission and confusion between visually similar instances. Extensive experiments demonstrate that R$^2$EC substantially challenges existing models in complex reasoning scenarios, paving the way for reasoning-centric REC.
\end{abstract}    
\section{Introduction}
\label{sec:intro}
{R}{eferring} expression comprehension (REC) aims to locate the visual target in an image guided by the given expression. REC connects image regions with natural language, which contributes to downstream vision-language tasks such as image captioning~\cite{jiang2022visual,peng2025patch,mao2022rethinking}, image editing~\cite{liu2024referring,pathiraja2025refedit,xu2025insightedit} and embodied intelligence~\cite{fan2023aerial, honerkamp2024language, huang2025roboground, jiang2025robot, liu2023aerialvln}. RefCOCO/+/g~\cite{mao2016generation,yu2016modeling} are three most popular benchmarks for REC, providing referring expressions for images in MS-COCO~\cite{lin2014microsoft} dataset, many previous works~\cite{2stageREC_kazemzadeh2014referitgame,2stageREC_rohrbach2016grounding,2stageREC_wang2019neighbourhood,2stageREC_yang2019dynamic,2stageREC_yu2018mattnet,2stageREC_zhang2018grounding,oneREC_dai2025multi,oneREC_kamath2021mdetr,oneREC_xiao2024hivg,oneREC_xiao2024oneref,oneREC_zheng2025look,oneREC_deng2021transvg,mllm_kosmos2,mllm_internvl2_5} have proposed various methods and achieved impressive results on these REC benchmarks. 

\begin{figure*}
    \centering
    \includegraphics[width=0.95\linewidth]{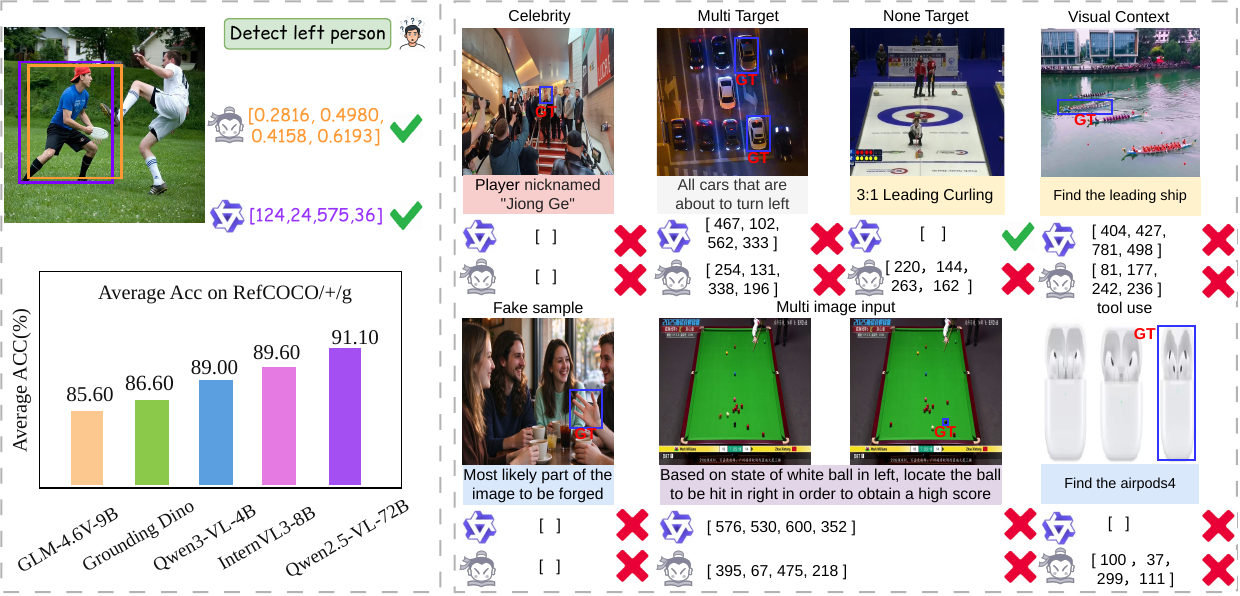}
    \caption{Comparison between RefCOCO and our proposed R$^2$EC benchmark. Left:Existing REC benchmarks such as RefCOCO mainly consist of simple scenarios, where state-of-the-art REC models attain strong performance. Right: When transferred to complex scenarios requiring multi-step reasoning, these models suffer substantial performance degradation. Our R$^2$EC is a comprehensive reasoning-centric benchmark spanning diverse dimensions; it reveals the limitations of current SOTA REC models and offers new insights for reliable model deployment in open-world and reasoning settings.}
    \label{fig:data_motivation}
\end{figure*}

However, these benchmarks are typically built under controlled, simplistic settings and mostly rely on direct natural language expressions to locate the visual targets. They fall short of reflecting real-world scenarios, in which user queries frequently take the form of indirect referring expressions that necessitate multi-step reasoning over both external knowledge and the global contextual cues within an image. As illustrated in Fig.~\ref{fig:data_motivation}, REC models that perform well on RefCOCO exhibit a substantial performance drop when evaluated under more complex real-world scenarios. LISA \cite{data_2024lisa} first extends referring segmentation into reasoning-centric paradigm. KnowDR-REC \cite{data_jin2026knowdr} further proposes a human-focused reasoning benchmark tailored for REC. However, these benchmarks still suffer from several critical limitations: insufficiently diverse visual scenarios, a closed single-target assumption, and the restriction to fixed single-image inputs.

\begin{figure*}
    \centering
    \includegraphics[width=0.95\linewidth]{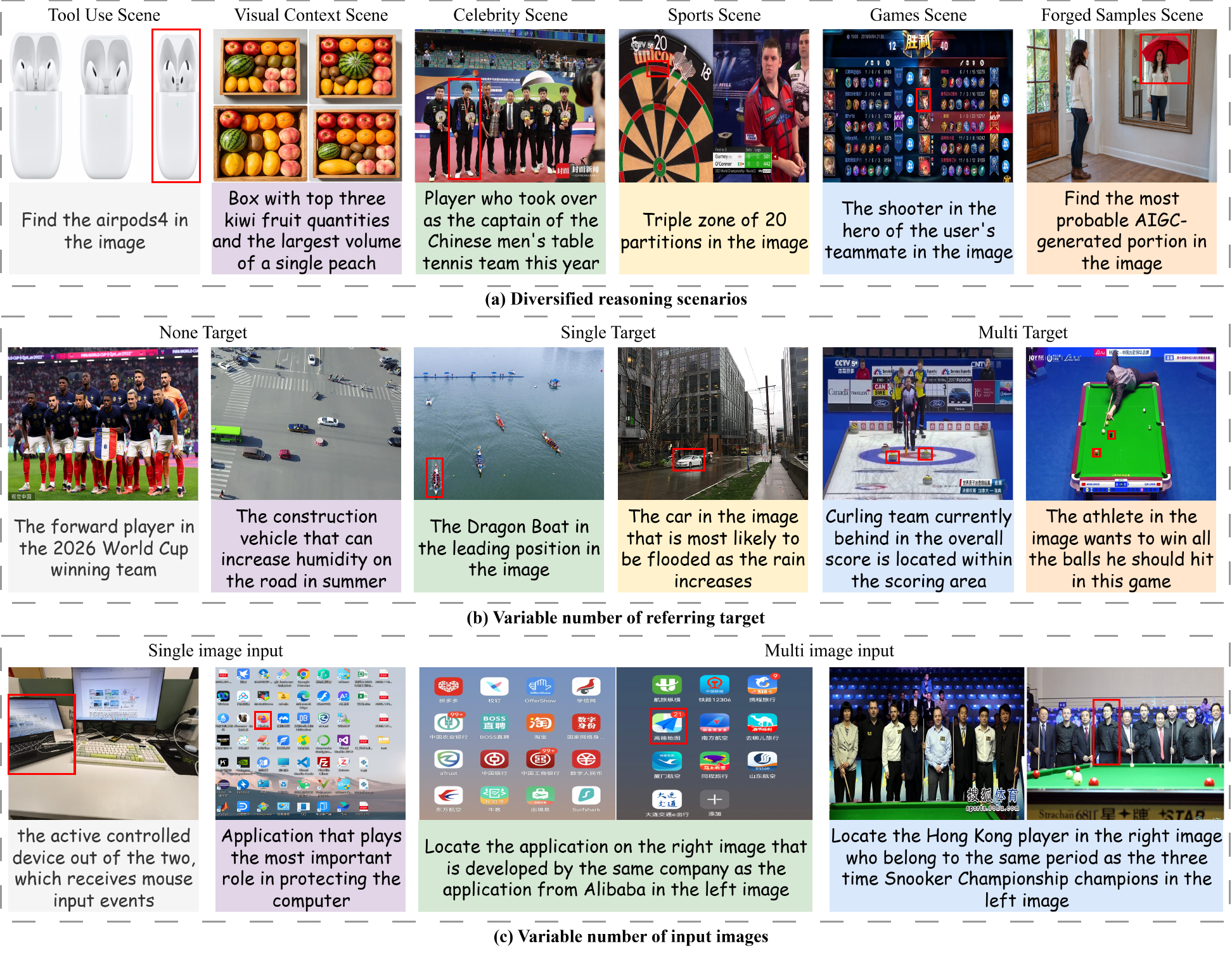}
    \caption{Examples of various challenges. (a) R$^2$EC includes diverse visual scenarios, including visual-context understanding in visually dense settings, forged-sample comprehension, artistic understanding, sports reasoning, etc., greatly expanding the visual scenarios for existing REC tasks (b) R$^2$EC includes variable target
    counts, covering none-target, single-target and multi-target samples. (c) R$^2$EC supports flexible input image quantities, accommodating both single-image and multi-image referring expression comprehension, and facilitating the study of cross-image reasoning for REC models.}
    \label{fig:data_vis}
\end{figure*}

To address the limitations of existing REC benchmarks, we introduce R\(^2\)EC, a reasoning-centric benchmark tailored for open-world REC. As is shown in Fig.~\ref{fig:data_vis}, R\(^2\)EC has three key characteristics: 1) diversified reasoning scenarios, including visual-context understanding in visually dense settings, forged-sample comprehension, artistic understanding, sports reasoning, proper-name grounding, etc., greatly expanding the visual scenarios available for existing REC tasks. 2) variable referring targets, covering none-target, single-target, and multi-target scenarios, which enables a more generalized task formulation for real-world scenarios. 3) flexible input image quantities, accommodating both single-image and multi-image referring expression comprehension, and facilitating the study of cross-image reasoning for REC.
Moreover, traditional Referring Expression Comprehension protocols are largely restricted to single-target scenarios, relying on binary Intersection-over
Union (IoU) thresholds that fail to generalize to complex, multi-target environments. To bridge this gap, we porpose generalized grounding accuracy Metric (GGA), which facilitates a balanced assessment of instance retrieval and hallucination suppression.

Finally, to address the recurring failure modes where MLLMs confuse co-located instances of the same semantic category or succumb to background visual distractors, we propose a  Progressive Reasoning Agent (ProRA). Rather than performing one-shot visual grounding, ProRA adopts a progressive coarse-to-fine reasoning pipeline: it breaks down a complex referring expression into a primary target descriptor and supporting sub-evidences, iteratively filtering out spurious regions through sequential evidence verification. Extensive evaluations across mainstream MLLMs demonstrate that ProRA effectively resolves complex visual ambiguities and substantially improves localization accuracy, offering a scalable and effective paradigm for multi-step referring expression reasoning.

Our main contributions are summarized as follows:
\begin{itemize}
    \item \textbf{Open-World Reasoning-Centric REC Benchmark}: We introduce R\(^2\)EC, an open-world REC benchmark with diverse reasoning scenarios, variable targets and flexible single/multi-image inputs.
    \item \textbf{Generalized Grounding Accuracy Metric}: We present Generalized Grounding Accuracy metric (GGA), a unified evaluation metric to comprehensively assess REC models under this generalized task setting, where traditional metrics are no longer applicable.
    \item \textbf{Progressive Reasoning Agent}: We develop a progressive reasoning agent that decouples complex expressions into core semantics and sub-evidences for sequential grounding, which alleviates target omission and ambiguity between visually similar instances.
\end{itemize}

\section{Related work}
\label{sec:formatting}
\subsection{Referring Expression Comprehension Benchmarks}
Traditional REC benchmarks, such as RefCOCO / + / g~\cite{mao2016generation,yu2016modeling}, assume a unique target per expression. G-RES~\cite{opendata_liu2023gres} extends this formulation to open-world settings with multiple or no targets, while Ref-Adv~\cite{opendata_akula2020words} and FineCops-Ref~\cite{opendata_liu2024finecops} use hard negatives to evaluate rejection of expressions with non-existent targets. LISA~\cite{data_2024lisa} introduces reasoning-centric referring segmentation, and KnowDR-REC~\cite{data_jin2026knowdr} develops a human-focused reasoning benchmark for REC. MMR~\cite{data_jang2025mmr} and MUSE~\cite{data_ren2024pixellm} further support multi-target reasoning segmentation and hierarchical object- and part-level segmentation. Despite these advances, existing benchmarks offer limited scene coverage and multi-target expression diversity, with rigid input image counts. We address these limitations with R$^2$EC, a reasoning-centric benchmark for open-world REC.

\subsection{Referring Expression Comprehension Methods}
Existing REC methods fall into two families: task-specific methods and multimodal large language model-based (MLLM) methods. MDETR~\cite{oneREC_kamath2021mdetr} integrates free-form expressions with DETR in an end-to-end framework, while Grounding DINO~\cite{oneREC_liu2024grounding} extends Transformer-based grounding to open-vocabulary settings. OneRef~\cite{oneREC_xiao2024oneref} adopts parameter-efficient fine-tuning to reduce trainable parameters. Despite strong performance on RefCOCO/+/g, specialist models struggle with complex expressions and reasoning-intensive tasks. MLLM-based methods exploit multimodal reasoning capabilities, with Ferret~\cite{mllm_ferret} and LLaVA-Grounding~\cite{mllm_llava_grounding} using explicit grounding tokens to predict target boxes. However, complex scenes and varying target counts remain challenging. We introduce R$^2$EC to address gaps in existing benchmarks and advance open-world reasoning grounding.

\section{Proposed Benchmark: R$^2$EC}
\subsection{Benchmark Construction}
To generate high-quality query–bounding box pairs, we propose a semi-automated annotation pipeline as depicted in Fig.~\ref{fig:rec_pipeline}, which comprises three steps:

\begin{figure*}[t]    
\centering    
\includegraphics[width=0.95\textwidth]    
{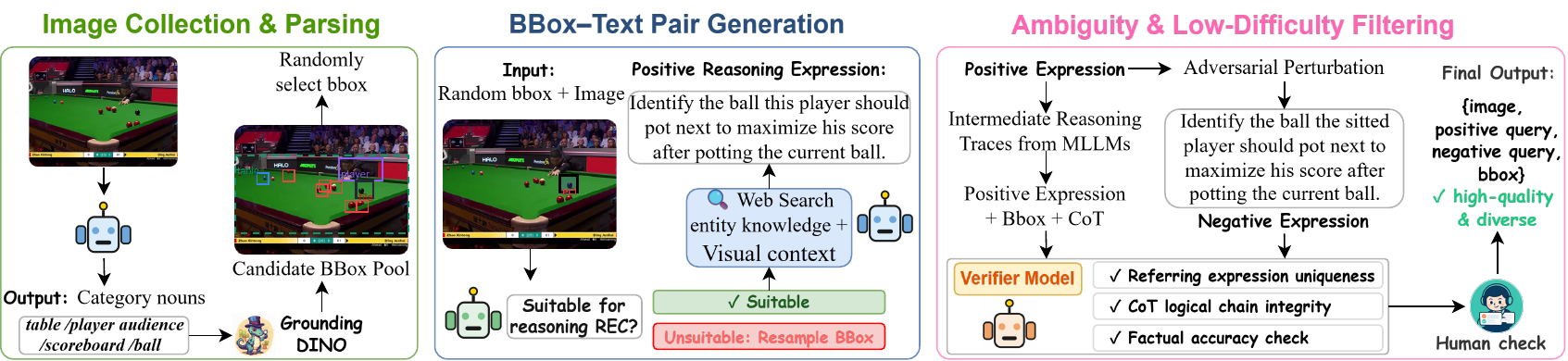}    
\caption{\textbf{Overview of the semi-automated annotation pipeline for constructing R$^2$EC.} The pipeline consists of three stages: (1) \textbf{Image Collection \& Parsing} extracts category nouns and builds a candidate box pool via Grounding DINO; (2) \textbf{BBox-Text Pair Generation} samples boxes to synthesize reasoning expressions using visual context and web knowledge; and (3) \textbf{Ambiguity \& Low-Difficulty Filtering} audits candidates and MLLM reasoning traces to produce high-quality $\{\text{image}, \text{query}, \text{bbox}\}$ samples.}
\label{fig:rec_pipeline}
\end{figure*}

\textbf{Image Collecting and Parsing.} We construct a diverse visual corpus comprising web-crawled images and specialized scenes from Calico~\cite{data_nguyen2025calico}, WebEyes~\cite{webeyes}, and RichArt~\cite{richart}. For forged-sample subset, we use text prompts to guide MLLM in manipulating specific image regions to generate localized forgeries. After removing corrupted, duplicate, and low-quality images, we employ MLLM to identify candidate object categories, optionally augmented with attributes such as color, action, and semantic role. These category descriptions serve as text prompts for Grounding DINO to localize object instances. We then filter out low-confidence and highly overlapping detections, retaining the remaining bounding boxes as the initial candidate pool.

\textbf{Bbox-Text Pair Generation.} For each image, we randomly select a candidate bounding box and assess the target’s suitability for reasoning-based referring expression comprehension, rejecting and resampling targets that are severely occluded, poorly localized, or difficult to distinguish. For a suitable target, an MLLM uses the image, bounding box, and surrounding context to generate a uniquely identifying referring expression, together with a structured evidence trace documenting cues such as attributes and spatial relations for subsequent annotation verification. When proper nouns or specialized concepts require external knowledge, web search provides supplementary information with sources retained.

\textbf{Ambiguity and low-difficulty sample filtering.} Following the generation of positive expressions, we construct negative expressions through entity swapping and spatial relation misalignment. An independent verifier then checks consistency across the image, bbox, referring expression, and cot data, ensuring unique target identification and visually grounded evidence. Textual errors trigger expression regeneration, while bboxes are replaced only upon localization errors. The verifier also filters out ambiguous, incomplete, unsupported, or linguistically flawed annotations. Each entry records the image ID, object category, bbox, referring expression, and evidence trace. Finally, annotations passing the verifier undergo voting by three dedicated annotators, with only unanimously approved samples retained for the final dataset.

\subsection{Benchmark Comparison}
Table~\ref{tab:benchmark_comparison} compares proposed R$^2$EC benchmark with existing benchmarks across multiple dimensions. Prior benchmarks mostly rely on constrained single-image, single-target settings. Although recent reasoning-centric works investigate variable target configurations, e.g., MUSE \cite{data_ren2024pixellm} and MMR \cite{data_jang2025mmr}, as well as multi-image grounding via Calico \cite{data_nguyen2025calico} and Migician \cite{data_multi_imageli2025migician}, they still lack sufficient reasoning depth, missing challenging multi-target interactions or substantial cross-image reasoning. To bridge this gap, R$^2$EC offers a unified evaluation framework featuring diverse reasoning scenarios, three target configurations (none-target, single-target, and multi-target), varied multi-target expressions, and flexible image inputs. Furthermore, it introduces Generalized Grounding Accuracy (GGA) to jointly assess target retrieval and hallucination suppression, establishing a comprehensive open-world benchmark for complex reasoning-centric REC.

\begin{table*}[t]
    \centering
    \newcommand{\benchfontsize}{\fontsize{7pt}{8.5pt}\selectfont}
    \benchfontsize
    \setlength{\tabcolsep}{3pt}
    \renewcommand{\arraystretch}{0.9}
    \caption{We categorize existing benchmarks into traditional benchmarks and reasoning-based benchmarks.
    \textbf{Diversified Reasoning Scenarios:} covers diverse visual and reasoning
    scenarios beyond existing REC settings.
    \textbf{Variable Referring Targets:} considers different numbers of referring targets, including none-target, single-target and multi-target scenarios.
    \textbf{Diversified Multi-target Expressions:} considers varied linguistic forms of multi-target referring expressions, including same-category multi-target utterances and event-reasoning multi-target cases.
    \textbf{Flexible Image Input Quantity:} considers REC scenarios involving different numbers of input images.
    \textbf{Generalized Grounding Evaluation:} evaluates grounding accuracy
    beyond the conventional single-target setting.}
    \label{tab:benchmark_comparison}
    \begin{tabularx}{0.98\textwidth}{
        l
        l
        *{4}{>{\centering\arraybackslash}X}
        c
    }
    \toprule
    \multirow{2}{*}{\textbf{Benchmarks}}
    & \multirow{2}{*}{\textbf{Venue}}
    & \multicolumn{4}{c}{\textbf{Dataset Characteristics}}
    & \textbf{Evaluation Metrics}
    \\
    \cmidrule(lr){3-6}
    \cmidrule(lr){7-7}
    &
    &
    \makecell{Diversified\\Reasoning Scenarios}
    &
    \makecell{Variable \\ Referring Targets}
    &
    \makecell{Diverse Multi-target \\ Expressions}
    &
    \makecell{Flexible Input\\Image Quantity}
    &
    \makecell{Generalized \\ Grounding}
    \\
    \midrule
    \multicolumn{7}{l}{\textbf{Traditional}} \\
    RefCOCO~\cite{yu2016modeling}
        & ECCV'16
        & & & & & \\
    OVDEval~\cite{opendata_yao2024evaluate}
        & AAAI'24
        & &  &  & & \\
    ReMeREC~\cite{opendata_hu2025remerec}
        & MM'25
        & &  &  & & \\
    FineCops-Ref~\cite{opendata_yang2025new}
        & TPAMI'25
        & &  & & & \\
    SOREC~\cite{opendata_goto2025referring}
        & ICCV'25
        &  & & & & \\
    RefDrone~\cite{sun2026refdrone}
        & CVPR'26
        &  & \checkmark & & & \checkmark \\

    \midrule
    \multicolumn{7}{l}{\textbf{Reasoning-based}} \\
    LISA~\cite{data_2024lisa}
        & CVPR'24
        & & &  & & \\
    MUSE~\cite{data_ren2024pixellm}
        & CVPR'24
        & & \checkmark &  & & \\
    Mmr~\cite{data_jang2025mmr}
        & ICLR'25
        & & \checkmark &  & & \\
    Calico~\cite{data_nguyen2025calico}
        & CVPR'25
        & & & \checkmark & \checkmark & \\
    Migician~\cite{data_multi_imageli2025migician}
        & ACL'25
        & & &  & \checkmark & \\
    KnowDR-REC~\cite{data_jin2026knowdr}
        & ACL'26
        & &  &  & & \\

    \addlinespace[1.5pt]
    \midrule
    \addlinespace[1.5pt]
    \rowcolor{red!7}
    \textbf{R$^2$EC (Ours)}
        & \textbf{--}
        & \textbf{\checkmark}
        & \textbf{\checkmark}
        & \textbf{\checkmark}
        & \textbf{\checkmark}
        & \textbf{\checkmark}
    \\
    \bottomrule
    \end{tabularx}
\end{table*}

\begin{figure*}[t]
    \centering
    \includegraphics[width=0.95\textwidth]
    {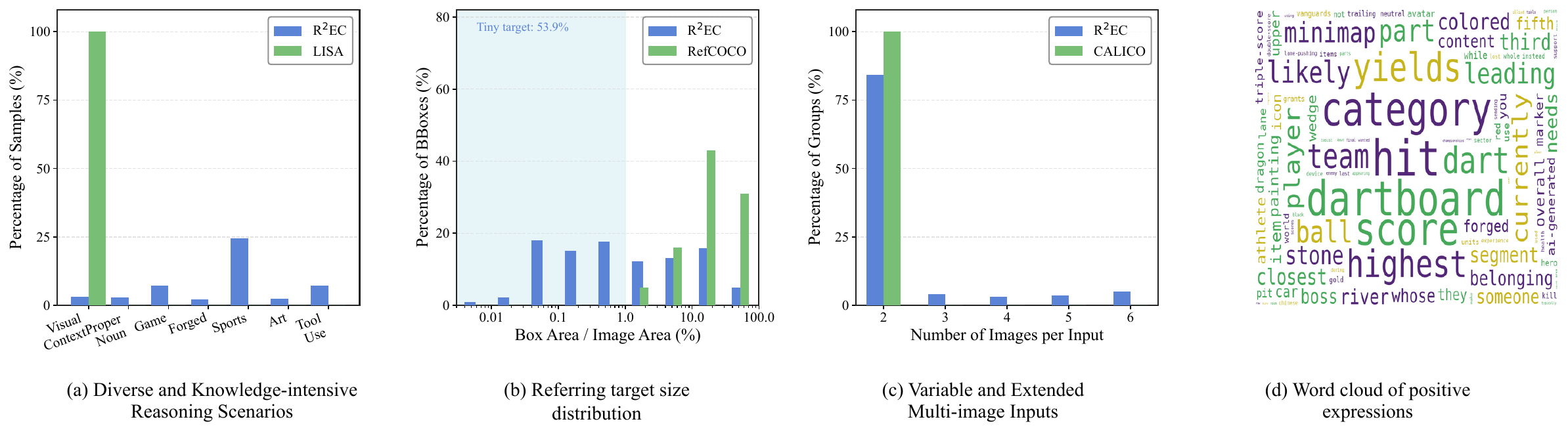}
    \caption{
    Statistical analysis of R$^2$EC.
(a) Distribution of diverse and knowledge-intensive reasoning scenarios, compared with LISA.
(b) Referring-target size distribution, where R$^2$EC contains a substantially higher proportion of tiny targets than RefCOCO.
(c) Distribution of the number of images per multi-image input group, compared with the fixed two-image setting of Calico.
(d) Word cloud of positive referring expressions, illustrating their lexical and semantic diversity.
}
\label{fig:data_analysis}
\end{figure*}

\subsection{Benchmark Analysis}
R$^2$EC contains 6,929 referring expressions across 7,341 images, comprising 7,719 object instances. Fig.\ref{fig:data_analysis} highlights three key challenges in R$^2$EC.

\textbf{1) Diverse and Knowledge-intensive Reasoning Scenarios.} As shown in Fig.~\ref{fig:data_analysis} (a), \(\text{R}^2\text{EC}\) spans seven distinct reasoning scenarios: \textit{visual context, proper nouns, games, forged samples, sports, art, and tool use}. These knowledge-demanding scenarios call for a combination of fine-grained visual understanding and specialized domain knowledge. In contrast, prior benchmarks such as LISA\cite{data_2024lisa} are heavily dominated by basic visual context scenarios with very limited coverage of specialized domains, demonstrating that proposed R$^2$EC benchmark offers substantially richer and more varied visual reasoning scenarios.

\textbf{2) Small Target Challenges.} Fig.~\ref{fig:data_analysis} (b) compares the referring target size distribution between $\text{R}^2\text{EC}$ and RefCOCO. While RefCOCO is predominantly composed of large-scale instances, more than half ($53.91\%$) of the targets in $\text{R}^2\text{EC}$ fall into the tiny-object regime (bounding-box area $< 1\%$ of the image), with $79.26\%$ occupying less than $10\%$. This high concentration of minute targets imposes rigorous demands on models for fine-grained perception and precise spatial grounding.

\textbf{3) Extended Multi-image Reasoning Inputs.} Fig.~\ref{fig:data_analysis} (c) compares the distribution of input-image counts between \(\text{R}^2\text{EC}\) and Calico. While Calico is predominantly limited to two-image settings, \(\text{R}^2\text{EC}\) supports inputs ranging from two to six images, offering greater flexibility in the number of visual inputs. Moving beyond the fixed image-pair constraint, R$^2$EC benchmark requires models to establish cross-image correspondences and integrate visual evidence across variable-length contexts, posing greater challenges for multi-image reasoning and accurate grounding.

\begin{figure*}
    \centering
    \includegraphics[width=0.95\linewidth]{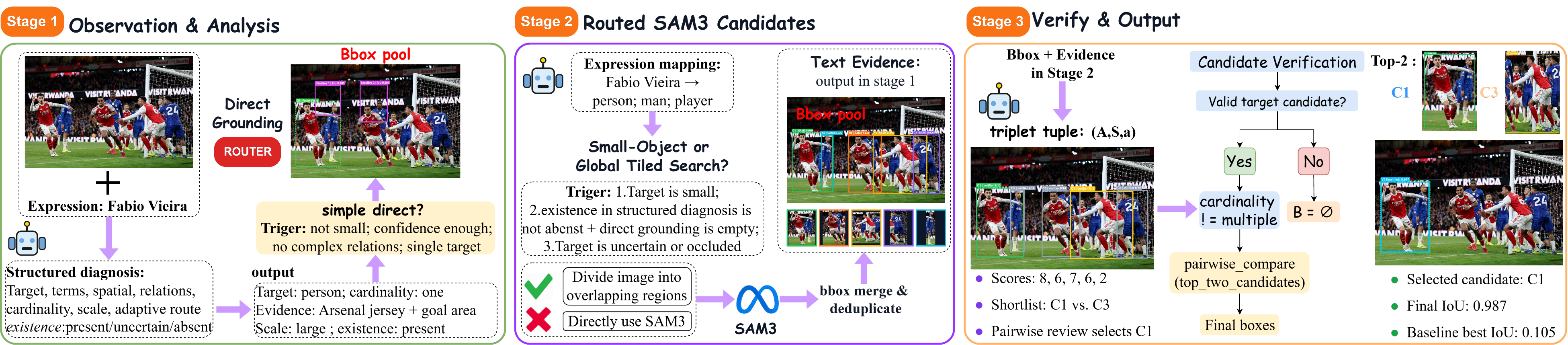}
    \caption{\textbf{Pipeline of Progressive Reasoning Agent (ProRA).} ProRA decomposes referring expression comprehension into three training-free stages: (1) \textbf{Observation and Analysis} parses query attributes $z$ and generates direct MLLM grounding $\mathcal{B}_d$; (2) \textbf{Routed SAM3 Candidates} applies generic phrase mapping $\mathcal{T}_q$ and adaptively routes full-image ($\mathcal{B}_s$) and tiled ($\mathcal{B}_t$) SAM3 detection to form a merged candidate pool $\mathcal{B}$; and (3) \textbf{Verification and Output} scores visual candidates and conducts pairwise review to produce the final predictions.}
    \label{fig:pra}
\end{figure*}

\subsection{Proposed Evaluation Metrics}
Conventional metrics assume that each expression refers to a unique target and therefore cannot directly evaluate none-target and multi-target cases. To accommodate the open-world referring expression comprehension settings, we propose Generalized Grounding Accuracy(GGA), an F1-based metric that uniformly measures target retrieval and hallucination suppression.
\begin{figure}
    \centering
    \includegraphics[width=0.95\linewidth]{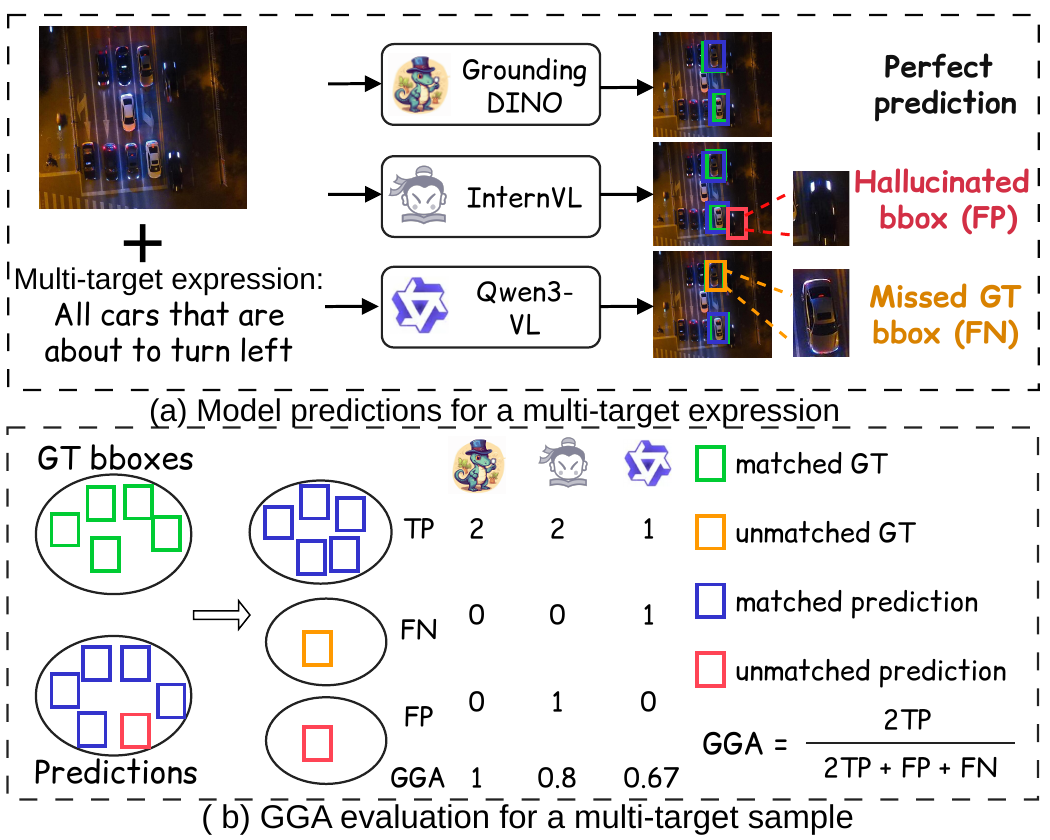}
    \caption{Illustration of GGA evaluation in a multi-target REC scenario.
    (a) Predictions of different REC models for a multi-target
    expression. A model may correctly retrieve all referred targets,
    produce an additional hallucinated box (false positive, FP), or
    miss a ground-truth target (false negative, FN).
    (b) GGA matches predicted bboxes with ground-truth bboxes and jointly accounts for true positives, false positives, and false negatives. It therefore rewards complete target retrieval while penalizing both hallucinated predictions and missed targets.
    }
    \label{fig:gga_evaluation}
\end{figure}
For the $i$-th sample, let
$\mathcal{G}_i$, $\mathcal{P}_i$, and $\mathcal{M}_i$ denote the ground-truth boxes, predicted boxes, and their one-to-one matches at an IoU threshold of $0.5$, respectively. We define
$\mathrm{TP}_i=|\mathcal{M}_i|$,
$\mathrm{FP}_i=|\mathcal{P}_i|-|\mathcal{M}_i|$, and
$\mathrm{FN}_i=|\mathcal{G}_i|-|\mathcal{M}_i|$. For samples with valid targets,
$\mathrm{GGA}_i=2\mathrm{TP}_i/(2\mathrm{TP}_i+\mathrm{FP}_i+\mathrm{FN}_i)$;
for none-target samples, $\mathrm{GGA}_i=1$ if the model returns no box
and $0$ otherwise. The final metric is
$\mathrm{GGA}=\frac{1}{N}\sum_{i=1}^{N}\mathrm{GGA}_i$.
Fig.~\ref{fig:gga_evaluation} illustrates how GGA penalizes both hallucinated predictions and missed targets.
This unified formulation consistently evaluates REC performance across none-target, single-target, and multi-target scenarios. For positive expressions, GGA balances instance-level precision and recall by jointly considering false positives and false negatives.
For negative expressions, it explicitly measures whether the model can suppress hallucinated predictions and correctly reject an invalid prediction.

\section{Progressive Reasoning Agent (ProRA)}
\label{sec:pra}
ProRA decomposes REC into three stages: \textbf{\textit{Observation and Analysis, Routed SAM3~\cite{sam3} Candidates, and Verification}}. Fig.~\ref{fig:pra} illustrates the overall pipeline. Given an input tuple $X=(\mathcal{I},q,j)$, where $\mathcal{I}=\{I_i\}_{i=1}^{m}$ denotes the set of input images, $q$ is the expression, and $j$ specifies the target image. All predicted coordinates are expressed in the coordinate system of $I_j$.

\subsection{Observation and Analysis}
For a single image, observation view is $I_o=I_j$; otherwise, $I_o$ is a labeled montage of $\mathcal{I}$. The adaptive encoder $\mathcal{T}(I,K)$ preserves a full-image thumbnail and uses at most $K$ local views, giving $V_o=\mathcal{T}(I_o,4)$ for observation and $V_d=\mathcal{T}(I_j,6)$ for grounding. MLLM outputs a tuple $z = (y, \mathcal{T}_q, \mathcal{R}, \mathcal{P}, \mathcal{A}, s, d, n, r, c_o)$, which denotes the \textit{target category, query terms, relational anchors, object parts, attributes, scale, density, cardinality, reasoning route, and confidence score}, respectively. Note that only $\mathcal{T}_q$ generates candidate boxes. Concurrently, direct grounding yields the normalized bboxes and corresponding confidence scores via $(\mathcal{B}_d, c_d) = F_{\mathrm{dir}}(V_d, q, z)$. Trigger flag \(e_d\) in Stage 2 is activated only if all three conditions hold: (1) \(\mathcal{B}_d\neq\emptyset\); (2) \(c_d\geq\tau_d\), where \(\tau_d\) is a confidence threshold for selecting the short route; and (3) the diagnosis identifies no need for relational reasoning and no challenging cases involving small, uncertain, or occluded targets, or multiple targets. Otherwise, ProRA enters the routed SAM3 candidates stage.

\subsection{Routed SAM3 Candidates}
To overcome limited world knowledge in SAM3, we leverage MLLM to map implicit category concepts in the expression to generic category descriptions. ProRA extracts a compact detector vocabulary $\mathcal{T}_q$ from $z$, falling back to observation response and original expression when structured parsing fails. Named entities are supplemented with their detectable category, such as \textit{person}, while original name and contextual evidence are retained for verification. When \(e_d\) is false, the diagnosed route requires target detection, SAM3 performs full-image detection to generate candidate boxes \(\mathcal{B}_s\), which are filtered using confidence and relative-area thresholds \((\tau_s,\alpha_s)\).
For small targets, an empty candidate pool, or routes requiring global search, ProRA further applies SAM3 to overlapping image crops with relaxed confidence and relative-area thresholds \((\tau_t,\alpha_t)\), where \(\tau_t<\tau_s\) and \(\alpha_t<\alpha_s\). Crop-level detections are mapped back to original image coordinates to form $\mathcal{B}_t$, improving small-target detection while retaining direct proposals $\mathcal{B}_d$.
Finally, we aggregate the proposals from all  sources into a unified candidate pool,
$\mathcal{B}=\operatorname{Merge}(\mathcal{B}_d\cup\mathcal{B}_s\cup\mathcal{B}_t)$,
where candidates with an IoU exceeding the deduplication threshold $\tau_{\mathrm{IoU}}$ against previously selected candidates are suppressed. We then retain at most $K_b$ candidates for verification, preserving each candidate's query term, proposal source, coordinates, and confidence score as verification evidence.

\begin{table*}
  \centering
  \caption{Performance comparison of baseline models on the R\(^2\)EC benchmark. Results are reported across nine task scenarios, alongside negative-sample accuracy (Neg. Acc.) and average performance (Avg.). Models are grouped into closed-source and open-source baselines to facilitate comparison.}
  \label{tab:r2ec_baselines}
  \setlength{\tabcolsep}{3pt}
  \renewcommand{\arraystretch}{1}
  {\fontsize{8}{9}\selectfont
  \begin{tabular}{lccccccccccc}
    \toprule
    Model & Visual Context & Proper Noun & Game & Forged & Multi-Target & Multi-Image & Tool Use & Sports & Art & Neg. Acc. & Avg. \\
    \midrule
    \multicolumn{12}{l}{\textit{Closed-source Models}} \\
    \midrule
    Claude Sonnet 4.6  & 33.94 & \textbf{31.66} & 2.61 & 35.56 & 10.82 & 61.48 & 57.50 & 16.82 & 50.00 & 23.91 & 32.43 \\
    GPT-5.6-luna      & 27.45 & 25.46 & 9.22 & 37.56 & 18.35 & 55.44 & 46.62 & 12.95 & 48.12& 52.96 & 33.41 \\
    GPT-5.4-mini    & 7.24 & 14.57 & 1.80 & 13.78 & 5.26 & 22.51 & 36.16 & 2.32 & 48.12 & 13.91 & 16.57 \\
    \midrule
    \multicolumn{12}{l}{\textit{Open-source Models}} \\
    \midrule
    Grounding DINO-SwinB
      & 25.41 & 16.07 & 1.51 & 0.33 & 13.79 & 43.45 & 31.19 & 10.99 & 29.33 & 6.00 & 17.81 \\
    InternVL3-8B
      & 6.46 & 4.02 & 0.00 & 1.78 & 9.67 & 21.10 & 10.30 & 0.41 & 25.00 & 55.48 & 13.42 \\
    InternVL3.5-8B
      & 7.06 & 0.50 & 0.00 & 6.67 & 14.80 & 42.36 & 6.25 & 0.18 & 20.62 & 18.96 & 11.74 \\
    Mistral-Small-3.2-24B
      & 3.45 & 0.50 & 0.00 & 4.00 & 1.34 & 3.94 & 6.13 & 0.53 & 15.63 & 55.83 & 9.13 \\
    Qwen2.5-VL-7B
      & 11.26 & 7.00 & 0.00 & 10.00 & 11.12 & 1.76 & 33.74 & 2.82 & 36.88 & \textbf{77.04} & 19.16 \\
    Qwen2.5-VL-32B
      & 25.83 & 23.00 & 0.40 & 27.44 & 18.58 & 45.67 & 45.88 & 10.53 & 47.50 & 60.09 & 30.49 \\
    Qwen3-VL-8B
      & 31.83 & 18.00 & 0.00 & 25.33 & 18.25 & 41.41 & 50.55 & 4.51 & 45.62 & 64.17 & 29.97 \\
    Qwen3.5-9B
      & 26.67 & 18.51 & 0.00 & 46.71 & 20.01 & 51.50 & 37.72 & 5.40 & 44.38 & 58.87 & 30.98 \\
    GLM-4.6V-9B
      & 31.11 & 28.93 & 4.00 & 46.15 & 24.26 & \textbf{73.41} & 49.90 & 17.76 & 53.12 & 13.65 & 34.23 \\     
    LLaVA-NeXT-34B
      & 21.88 & 16.07 & 0.00 & 12.12 & 9.95 & 2.16 & 39.53 & 6.86 & \textbf{50.56} & 11.65 & 17.08 \\
    Muse Glimmer-30B
      & 32.96 & 24.12 & 0.80 & 36.44 & 12.43 & 46.25 & \textbf{59.43} & 8.51 & 42.92 & 73.48 & 33.73 \\
    Gemma4-31B
      & \textbf{43.21} & 23.62 & \textbf{22.85} & \textbf{49.33} & \textbf{24.86} & 71.19 & 51.16 & \textbf{25.13} & 45.63 & 68.96 & \textbf{42.59} \\
    \bottomrule
  \end{tabular}
  }
\end{table*}

\subsection{Verification and Output}

Verifier examines annotated image and candidate crops, and returns \((A,S,a)\), where \(A\) denotes selected candidate indices, \(\mathcal{S}\) contains corresponding scores (\(S_i\in[0,10]\)), and \(a\) is an abstention indicator. An explicit existence state $e\in\{\text{present},\text{uncertain},\text{absent}\}$ supports none-target cases, where a confident \textit{absent} decision or rejection of all candidates yields $A=\emptyset$. For non-plural queries, a small Top-2 score gap triggers pairwise review. Ties are resolved using detector ranking when its confidence gap is sufficient, or direct MLLM comparison otherwise. For multi-target queries, pairwise elimination is disabled to retain all valid candidates, followed by removal of weak or redundant boxes. The resulting empty, single, or multiple boxes are normalized to $[0,1000]$ to yield $\widehat{\mathcal{B}}$. ProRA remains training-free and self-contained because all execution states are confined to the current sample.
\section{Experiment}
To comprehensively evaluate the R$^2$EC and assess the effectiveness of ProRA, we benchmark 15 representative models, including closed-source MLLMs, open-source MLLMs, and specialized REC model.
Closed-source MLLMs include Claude Sonnet 4.6, GPT-5.6-luna, and GPT-5.4-mini.
Open-source MLLMs include InternVL3-8B~\cite{mllm_internvl3}, InternVL3.5-8B~\cite{mllm_internvl3.5}, Qwen3.5-9B~\cite{qwen3.5}, Qwen2.5-VL-7B~\cite{mllm_qwen2.5vl} and Qwen2.5-VL-32B~\cite{mllm_qwen2.5vl}, Qwen3-VL-8B~\cite{mllm_qwen3-vl}, Mistral-Small-3.2-24B, GLM-4.6V-9B~\cite{mllm_glm4.5/4.6v_2025}, LLaVA-NeXT-34B~\cite{mllm_llava_next34b}, Muse Glimmer-30B~\cite{mllm_muse_glimmer30b}, and Gemma4-31B~\cite{mllm_gemma4}.
We also evaluate the specialized model Grounding DINO~\cite{oneREC_liu2024grounding}. Experimental results demonstrate that R$^2$EC poses greater challenges, with all models exhibiting notable performance degradation, underscoring its effectiveness in assessing real-world grounding capabilities. Further, ProRA is proved to be an intuitive but effective reasoning
strategy to improve model performances in R$^2$EC.

\subsection{Full Evaluation on R$^2$EC Benchmark}
We evaluate grounding accuracy on R$^2$EC using GGA metric, with results reported in Table~\ref{tab:r2ec_baselines}. Gemma4-31B achieves the highest average score of 42.59, demonstrating strong grounding capabilities. Model size alone does not determine performance, Qwen3.5-9B substantially outperforms the much larger LLaVA-NeXT-34B. Grounding DINO remains competitive with several MLLMs on \textit{Visual Context}, MLLMs perform better on knowledge-intensive scenarios such as \textit{Proper Noun}, suggesting benefits from pre-trained  knowledge. \textit{Game}, \textit{Sports}, and \textit{Multi-Target} remain challenging even for the strongest models. The results reveal persistent limitations of existing models on reasoning-centric settings, underscore the need for R$^2$EC as a benchmark for evaluating and advancing reasoning-centric REC.

\subsection{Effectiveness Analysis of ProRA}
Table~\ref{tab:pra_effectiveness} evaluates ProRA across three MLLM backbones on R$^2$EC. ProRA delivers consistent, substantial average GGA improvements for InternVL-3.5-8B and InternVL-3-8B, bringing absolute gains of 9.67 and 8.93 points respectively. Its progressive reasoning mechanism helps disentangle complex target relationships and capture domain-specific cues, yielding consistent gains across the majority of subsets for both InternVL variants. These observations demonstrate that ProRA is broadly beneficial and can effectively augment the reasoning-grounding capability of MLLMs, showing strong promise for boosting performance on challenging reasoning-centric REC.

\begin{table*}[t]
    \centering
    \caption{Effectiveness of ProRA across MLLM backbones on proposed R$^2$EC. The best result within each pair is highlighted in bold, and absolute gains in the average score are shown in red.}
    \label{tab:pra_effectiveness}
    \setlength{\tabcolsep}{4pt}
    \renewcommand{\arraystretch}{0.9}
    \resizebox{\textwidth}{!}{
    \begin{tabular}{l*{11}{c}}
        \toprule
        Model
        & Visual Context
        & Proper Noun
        & Game
        & Forged
        & Multi-Target
        & Multi-Image
        & Tool Use
        & Sports
        & Art
        & Neg. Acc.
        & Avg. \\
        \midrule
        InternVL-3.5-8B
      & 7.06 & 0.50 & 0.00 & 6.67 & 14.80 & 42.36 & 6.25 & 0.18 & 20.62 & 18.96 & 11.74 \\
        \quad + ProRA
        & 17.77 & 13.69 & 0.00 & 4.36 & 14.85 & 39.05 & 23.11 & 12.06 & 34.38 & 40.87 & \textbf{21.41}\,({\color{red}$\uparrow$9.67}) \\
        \midrule
        InternVL-3-8B
      & 6.46 & 4.02 & 0.00 & 1.78 & 9.67 & 21.10 & 10.30 & 0.41 & 25.00 & 55.48 & 13.42 \\
        \quad + ProRA
        & 14.44 & 12.22 & 0.00 & 17.96 & 13.97 & 46.83 
        & 17.37 & 6.93 & 27.72 & 66.09 & \textbf{22.35}\,({\color{red}$\uparrow$8.93}) \\
        \midrule
        Qwen2.5-VL-7B
        & 11.26 & 7.00 & 0.00 & 10.00 & 11.12 & 1.76 & 33.74 & 2.82 & 36.88 & 77.04 & \textbf{19.16} \\
        \quad + ProRA
        & 11.37 & 8.33 & 0.00 & 18.53 & 8.16 & 20.22 & 14.23 & 2.93 & 32.71 & 60.00 & 17.65\,({\color{gray}$\downarrow$1.51}) \\
        \bottomrule
    \end{tabular}
    }
\end{table*}

\subsection{Ablation Analysis of ProRA}
To validate ProRA’s components, we conduct ablations  with InternVL3-8B in Table ~\ref{tab:ablation_pra}. We compare the plain baseline, baseline with verification only, and full ProRA with routed SAM3 candidates plus verification. Adding verification brings a 4.96 overall gain, mainly benefiting Art and Neg. subsets. Incorporating routed SAM3 further lifts average performance by 8.93, with notable gains on hard subsets including Multi-Image, Forged and Proper Noun. This confirms verification refines reasoning outputs, routed SAM3 provides informative visual candidates, and the two components complement each other for challenging reasoning-centric referring expression comprehension settings.

\begin{table*}[t]
\centering
\caption{Ablation study of ProRA components on $\text{R}^2\text{EC}$ under InternVL3-8B. The best result within each subset is highlighted in bold. Red numbers indicate absolute gains over the baseline. The better average in each pair is bolded.}
\label{tab:ablation_pra}
\setlength{\tabcolsep}{1.5pt}
\renewcommand{\arraystretch}{0.95}
\footnotesize
\begin{tabular}{@{}l ccccccccccc@{}}
\toprule
Model & Visual Context & Proper Noun & Game & Sports & Forged & Multi-Target & Multi-Image & Tool Use & Art & Neg. & Avg. \\
\midrule
Baseline & 6.46 & 4.02 & 0.00 & 1.78 & 9.67 & 21.10 & 10.30 & 0.41 & 25.00 & 55.48 & 13.42 \\
Baseline + Verification & 9.76 & 5.07 & 0.00 & 3.33 & 4.24 & 6.49 & 25.57 & 15.92 & \textbf{33.21} & \textbf{80.17} & \textbf{18.38}{\scriptsize\textcolor{red}{($\uparrow$4.96)}} \\
Baseline + Routed SAM3 + Verification & \textbf{14.44} & \textbf{12.22} & 0.00 & \textbf{6.93} & \textbf{17.96} & \textbf{13.97} & \textbf{46.83} & \textbf{17.37} & 27.72 & 66.09 & \textbf{22.35}{\scriptsize\textcolor{red}{($\uparrow$8.93)}} \\
\bottomrule
\end{tabular}
\end{table*}

\subsection{Generalization Analysis of ProRA}
To evaluate ProRA's generalizability, we test three MLLM backbones on the public LISA dataset, using SAM to generate segmentation masks and reporting gIoU and cIoU on both splits. As shown in Table~\ref{tab:pra_lisa}, ProRA consistently improves both metrics across all backbones. Qwen2.5-VL-8B achieves the largest average gIoU gain of 23.31 points, while InternVL-3.5 obtains the largest average cIoU gain of 16.85 points. Gains on  Qwen2.5-VL-8B, are smaller but consistent, suggesting that ProRA particularly benefits weaker backbones while remaining effective across model capabilities. These results support ProRA's generalization beyond R$^2$EC to reasoning-based segmentation.

\begin{table}[t]
    \centering
    \caption{Effectiveness of ProRA on the public LISA benchmark. Avg.\ denotes the arithmetic mean over the
    validation and test splits. Red numbers indicate absolute
    gains over the corresponding baseline.
    The better average in each pair is bolded.}
    \label{tab:pra_lisa}
    \setlength{\tabcolsep}{2pt}
    \renewcommand{\arraystretch}{0.9}
    \footnotesize
    \begin{tabular}{@{}lcccccc@{}}
        \toprule
        & \multicolumn{3}{c}{gIoU}
        & \multicolumn{3}{c}{cIoU} \\
        \cmidrule(lr){2-4} \cmidrule(lr){5-7}
        Model & Val & Test & Avg. & Val & Test & Avg. \\
        \midrule
        InternVL-3.5
            & 24.02 & 26.54 & 25.28
            & 21.05 & 18.90 & 19.98 \\
        \quad + ProRA
            & 42.97 & 40.41
            & \textbf{41.69}\,{\scriptsize\textcolor{red}{($\uparrow$16.41)}}
            & 40.44 & 33.21
            & \textbf{36.83}\,{\scriptsize\textcolor{red}{($\uparrow$16.85)}} \\
        \midrule
        InternVL-3
            & 23.41 & 17.25 & 20.33
            & 21.30 & 19.56 & 20.43 \\
        \quad + ProRA
            & 38.06 & 35.98
            & \textbf{37.02}\,{\scriptsize\textcolor{red}{($\uparrow$16.69)}}
            & 28.01 & 27.75
            & \textbf{27.88}\,{\scriptsize\textcolor{red}{($\uparrow$7.45)}} \\
        \midrule
        Qwen2.5-VL-8B
            & 8.35 & 4.92 & 6.64
            & 13.77 & 7.87 & 10.82 \\
        \quad + ProRA
            & 32.71 & 27.17
            & \textbf{29.94}\,{\scriptsize\textcolor{red}{($\uparrow$23.31)}}
            & 24.89 & 19.11
            & \textbf{22.00}\,{\scriptsize\textcolor{red}{($\uparrow$11.18)}} \\
        \bottomrule
    \end{tabular}
\end{table}

\section{Conclusion}
In this paper, we introduce R$^2$EC, a reasoning-centric benchmark for open-world REC spanning  knowledge-intensive scenarios with variable numbers of input images and referring targets. Extensive experiments reveal substantial limitations of existing MLLMs in reasoning-intensive REC. For unified evaluation, we propose Generalized Grounding Accuracy (GGA), an F1-based metric assessing target retrieval and hallucination suppression across none-target, single-target, and multi-target settings. Furthermore, we introduce Progressive Reasoning Agent (ProRA), a training-free framework that decouples complex expressions into core semantics and sub-evidences for coarse-to-fine iterative grounding. ProRA mitigates target omission and visual ambiguity, improving performance across multiple backbones, particularly on challenging reasoning samples. 
\section*{LLM Usage Statement}
We used MLLM to generate initial R$^2$EC annotations, with all samples manually reviewed and corrected. We also used LLM assistance with English writing and LaTeX formatting.
{
    \small
    \bibliographystyle{ieeenat_fullname}
    \bibliography{main}
}

\end{document}